\documentclass[11pt,a4paper]{article}

\usepackage[T1]{fontenc}
\usepackage{lmodern}
\usepackage[margin=27mm]{geometry}
\usepackage{amsmath,amssymb,booktabs}
\usepackage{titlesec}
\usepackage{cite}
\usepackage[hidelinks,hyperfootnotes=false]{hyperref}

\newcommand{\paperTitle}{
    Federated Learning Beyond Training: From Keeping Data Local to Keeping Decisions Private
}

\newcommand{\paperAuthors}{
    Yan Sun \qquad Dacheng Tao
}
\newcommand{\paperAffiliations}{
    Yan Sun and Dacheng Tao are with the College of Computing
    and Data Science, Nanyang Technological University,
    Singapore (e-mail: \texttt{yansun@ntu.edu.sg};
    \texttt{dacheng.tao@ntu.edu.sg}).
}

\hypersetup{
    pdftitle={\paperTitle},
    pdfauthor={Yan Sun, Dacheng Tao}
}

\titleformat{\section}
    {\normalfont\large\bfseries}
    {\thesection}{0.7em}{}

\titleformat{\subsection}
    {\normalfont\normalsize\bfseries}
    {\thesubsection}{0.7em}{}

\titlespacing*{\section}{0pt}{2ex}{1ex}
\titlespacing*{\subsection}{0pt}{1.6ex}{0.6ex}

\allowdisplaybreaks

\begin{document}

\begin{center}
    {\fontsize{18pt}{22pt}\selectfont
    \bfseries \paperTitle\par}
    \vspace{1em}
    {\large \paperAuthors\par}
\end{center}

\begingroup
    \renewcommand{\thefootnote}{}
    \footnotetext{\paperAffiliations}
\endgroup
\vspace{0.8em}

\noindent\textbf{Abstract.}
Federated learning began with a practical question. How much can
participants learn together when they cannot pool their examples?
We review how this constraint shaped optimization, communication,
generalization, and privacy in federated training. Foundation models
bring two further questions into focus. When data owners and compute
providers differ, a scheduler can change which sources contribute to
training. When a deployed model serves a user, its responses can
elicit private information even if its parameters remain frozen.
We argue that federated systems should specify whose data contribute
to training and who can observe the final decision at inference.
For training, we formulate a time-to-quality objective subject to
data placement and source coverage constraints. For inference, we
distinguish the information revealed by the decision from the
additional information revealed by the interaction. In a binary
selection task, a provider that observes an accurate decision must
learn something about the private choice. Returning both alternatives
allows exact local selection without this disclosure under explicit
conditions. A separate random-access example shows how the cost of a
common response can grow with the number of independent alternatives.

\section{Introduction}\label{sec:intro}

A decade ago, federated learning (FL) emerged as a way to train models
on decentralized data without collecting the underlying examples in
one place~\cite{mcmahan2017communication}.
An early application was mobile keyboard prediction, where private
text remained on users' devices~\cite{hard2018federated}.
Today, a writing assistant may draw on a user's draft and previous
correspondence to complete a single sentence~\cite{chen2019gmail}.
Both applications aim to predict text. Yet when prediction requires
sending private context to a remote service, inference can recreate
the data centralization problem that FL sought to alleviate during
training~\cite{zaman2026inferential}.

The usefulness of foundation models often depends on personal context
acquired after training~\cite{salemi2024lamp}.
A model may know how to draft a persuasive reply without knowing
what the writer has already promised. A multilingual model may know
several meanings of a technical term without knowing which one a
particular laboratory uses. Such context may be essential to a
single decision, yet rarely needs to become a permanent part
of a shared model.

The interaction itself can also become a source of training data.
Conversation histories can support self-supervised learning without
manual annotation, while revisions and behavioral feedback can provide
implicit supervision. Information shared to complete a task may thus
be retained or reused for purposes beyond the user's original intent.
Even with model parameters frozen, a sequence of interactions can
reveal personal attributes and behavioral patterns that are difficult
to infer from any single request~\cite{zaman2026inferential}.
\textit{How can users benefit from foundation models while retaining
control over what they disclose during inference?}

This question extends the traditional scope of FL. Over the past
decade, much of the field has focused on how to train accurate models
efficiently while keeping data local. Researchers have studied
optimization under statistical and system heterogeneity, compared
centralized and decentralized coordination, and developed methods to
reduce communication overhead. Theoretical work has examined how
these choices affect convergence and generalization.

Foundation models are also changing the infrastructure of training~\cite{lin2025survey}.
In early cross-device deployments, each client typically contributed
a local dataset and modest computing resources~\cite{bonawitz2019towards}.
Today, one institution may hold the data, another may operate
geographically distributed clusters with different generations of
accelerators, and a third may offer predictions while keeping its
model weights private~\cite{yan2026hexiscale,jaghouar2024intellect,
seo2026federated}.
The conventional view of a client as a worker that trains locally
and periodically returns updates obscures a central design question.
When different parties control data, computation, and models, which
part of the task should each perform?

We argue that a federated system should specify \emph{whose data
contribute to training} and \emph{who can observe the decision at
inference}. Both questions arise when independently governed parties
delegate computation.

\textbf{First, a training schedule should be evaluated against the
statistical objective it is meant to serve.}
Unequal local work can change the effective weights of participating
clients~\cite{wang2020tackling}. Across clusters, infrequent
synchronization makes substantial local work
possible~\cite{douillard2023diloco}. If only one site may process a
minority-language corpus, reallocating its work to a faster site
with different data can improve throughput while reducing exposure
to that language. Comparisons should hold the intended source
mixture and quality targets fixed.

\textbf{Second, privacy at inference should be an independent
objective of federated systems.}
Local and remote models can already cooperate on a
request~\cite{seo2026federated,siyan2025papillon}.
We propose to make the observability of the final decision an
explicit design choice. A translation service could return several
interpretations of a technical term and their conditions of use.
The client could select one using the confidential project context.
If a follow-up identifies the selected interpretation, the service
may learn the choice even though the client made it locally.
Permission to answer a request and permission to reuse the
interaction for training should be granted separately.

Both directions seek to preserve decentralized control over
information, but the object of protection changes. In federated
training, secure aggregation allows a server to recover an aggregate
without observing individual updates~\cite{bonawitz2017practical}.
A personalized prediction, however, may depend on a fact known only
to one user. Concealing that user's contribution among many others
offers little guidance on how to use the fact without revealing it
to the provider. \textit{The central question for private inference
is who must know what to produce the final answer.}

We develop a client-side architecture and study two analytical
examples. The first isolates the disclosure forced by an observable
decision. The second isolates the communication cost of a response
that must serve many private choices. These examples motivate
testable predictions about deployed systems. We leave their
empirical evaluation to future work.

Sections~\ref{sec:history} and~\ref{sec:stat} review the development
of federated optimization and generalization theory.
Section~\ref{sec:systems} examines training across heterogeneous
clusters and data sources. Sections~\ref{sec:use}--\ref{sec:limits}
develop the case for private inference, present the architecture,
and analyze its limits. Section~\ref{sec:agenda} considers competing
perspectives and outlines priorities for future research.

\section{How Training Became the Organizing Problem}\label{sec:history}
\subsection{From Distributed Computation to Decentralized Data Ownership}
\label{sec:distributed_to_federated}

FL builds on distributed optimization and large-scale machine learning~\cite{dean2012large,li2014communication}.
Data-parallel systems and parameter servers allow workers to train
a shared model by exchanging gradients or parameters. In a conventional
data center, one organization typically controls both data and compute,
giving it flexibility in how it partitions data and schedules work.

For example, random partitioning can make local gradients representative
of the global gradient in expectation. Reassigning batches from slow or
failed workers can reduce delays without changing the training data.
These freedoms allow system designers to focus on scalability,
communication efficiency, and convergence.

Such flexibility diminishes when mobile devices, sensors, and
independent institutions generate and retain their own data.
Privacy requirements, transfer costs, and institutional boundaries
can make centralized collection impractical. These constraints
motivated federated optimization and the development of FL~\cite{konevcny2016federated,
mcmahan2017communication,kairouz2021advances}.

In conventional distributed learning, designers often choose data
partitions for efficiency. In FL, user behavior, geography, and
data governance largely determine the partition. Clients may differ
in both data distribution and computing capacity, bandwidth, and
availability~\cite{bonawitz2019towards,li2020federated}. Statistical and system heterogeneity interact
when resource constraints limit which data contribute to training.

\paragraph{The learning objective.}
Consider $m$ clients, each holding a private dataset
$\mathcal{D}_i=\{z_{ij}\}_{j=1}^{n_i}$, with $n=\sum_{i=1}^{m}n_i$
samples in total. For shared parameters $\mathbf{w}\in\mathbb{R}^{d}$,
client $i$ has local empirical risk
\begin{equation}
    f_i(\mathbf{w})
    =
    \frac{1}{n_i}
    \sum_{j=1}^{n_i}
    \ell(\mathbf{w};z_{ij}),
    \label{eq:local_objective}
\end{equation}
where $\ell(\mathbf{w};z_{ij})$ is the loss on sample $z_{ij}$.
For $p_i\ge0$ with $\sum_{i=1}^m p_i=1$, the learning problem is
\begin{equation}
    \min_{\mathbf{w}\in\mathbb{R}^d} f(\mathbf{w}),
    \qquad f(\mathbf{w}):=\sum_{i=1}^{m}p_i f_i(\mathbf{w}).
    \label{eq:fl}
\end{equation}
The choice of $p_i$ determines how much client $i$ contributes
to the objective.

Setting $p_i=n_i/n$ gives each sample equal weight and recovers
the empirical risk over the pooled data,
\begin{equation}
    f(\mathbf{w})
    =
    \frac{1}{n}
    \sum_{i=1}^{m}
    \sum_{j=1}^{n_i}
    \ell(\mathbf{w};z_{ij}).
    \label{eq:centralized_erm}
\end{equation}
Setting $p_i=1/m$ gives each client equal weight regardless of
dataset size. More generally, the weights can reflect the deployment
population, fairness goals, or robustness requirements~\cite{mohri2019agnostic,kairouz2021advances}.

\paragraph{Federated averaging.}
Federated Averaging (\texttt{FedAvg})~\cite{mcmahan2017communication} reduces communication
by allowing clients to perform multiple local updates between
global synchronizations.

At round $t\in\{0,\ldots,T-1\}$, the server broadcasts $\mathbf{w}_t$
to a subset $S_t\subseteq\{1,\ldots,m\}$ of $m_p$ clients.
Each client takes $K$ local stochastic gradient descent (SGD) steps,
and the server averages the resulting models:
\begin{equation}
    \begin{aligned}
        \mathbf{w}_{i,0}
        &=\mathbf{w}_t,\\
        \mathbf{w}_{i,k+1}
        &=\mathbf{w}_{i,k}
        -\eta\mathbf{g}_{i,k},
        \qquad k=0,\ldots,K-1,\\
        \mathbf{w}_{t+1}
        &=\sum_{i\in S_t}
        \alpha_{it}\mathbf{w}_{i,K},
    \end{aligned}
    \label{eq:round}
\end{equation}
where $\eta>0$, $\alpha_{it}\geq0$, and
$\sum_{i\in S_t}\alpha_{it}=1$. Weighting by sample size gives
$\alpha_{it}=n_i/\sum_{j\in S_t}n_j$. We suppress the round index
on local iterates and gradients.
Let $\mathcal{F}_{t,k}$ contain the history just before the
$k$th local minibatches are sampled, including the current iterates
and the participation decisions made so far. Assume
\begin{equation}
    \mathbb{E}[\mathbf{g}_{i,k}\mid\mathcal{F}_{t,k}]
       =\nabla f_i(\mathbf{w}_{i,k}).
    \label{eq:unbiased_gradient}
\end{equation}
With full participation, $K=1$, and $\alpha_{it}=p_i$,
the tower property gives
\begin{equation}
    \begin{aligned}
        \mathbb{E}\left[
        \mathbf{w}_{t+1}\mid\mathbf{w}_t
        \right]
        &=
        \mathbf{w}_t
        -\eta\sum_{i=1}^{m}
        p_i\nabla f_i(\mathbf{w}_t)=
        \mathbf{w}_t-\eta\nabla f(\mathbf{w}_t).
    \end{aligned}
    \label{eq:fedavg_centralized}
\end{equation}
Thus, in expectation, one round coincides with a centralized
gradient descent step.

\paragraph{The communication--computation trade-off.}
Under full participation and a fixed number of gradient evaluations
per client, increasing $K$ reduces the number of synchronization
rounds. This trade-off has motivated research on local SGD and
communication-efficient optimization~\cite{stich2018local,woodworth2020local,
sun2023fedspeed}.

Longer local runs also change where clients evaluate their gradients.
For general $K$, assume full participation, $\alpha_{it}=p_i$, and
unbiased gradients conditional on the history before each local step.
The expected update decomposes as
\begin{equation}
    \begin{aligned}
    \mathbb{E}_t[\mathbf{w}_{t+1}]
    &=
    \mathbf{w}_t
    -\eta\sum_{i=1}^{m}p_i
    \sum_{k=0}^{K-1}
    \mathbb{E}_t\left[
    \nabla f_i(\mathbf{w}_{i,k})
    \right]\\
    &=
    \mathbf{w}_t
    -\eta K\nabla f(\mathbf{w}_t)
    -\eta K\boldsymbol{\delta}_t,
    \end{aligned}
    \label{eq:fedavg_decomposition}
\end{equation}
where $\mathbb{E}_t[\cdot]$ conditions on the history at the start
of round $t$, and
\begin{equation}
    \boldsymbol{\delta}_t
    :=
    \frac{1}{K}
    \sum_{i=1}^{m}p_i
    \sum_{k=0}^{K-1}
    \mathbb{E}_t\left[
    \nabla f_i(\mathbf{w}_{i,k})
    -\nabla f_i(\mathbf{w}_t)
    \right]
    \label{eq:local_gradient_discrepancy}
\end{equation}
measures how far the expected average local gradient departs from
the global gradient at $\mathbf{w}_t$.

For $K=1$, $\boldsymbol{\delta}_t$ vanishes. For $K>1$, it can be
nonzero even with identical local objectives because the iterates
move. Statistical heterogeneity can amplify this discrepancy as
clients follow different local trajectories, a phenomenon closely
related to client drift~\cite{li2019convergence,
karimireddy2020scaffold,wang2020tackling}.

The central challenge is to determine how much local work can
reduce communication while preserving progress on the global
objective. This question has shaped federated optimization algorithms
and analyses of their convergence and generalization.

\subsection{Federated Optimization under Statistical and
System Heterogeneity}
\label{sec:federated_optimization}

Since \texttt{FedAvg}, a central challenge in federated optimization
has been the interaction between statistical and system
heterogeneity~\cite{kairouz2021advances,li2020federated}. Local data distributions vary across users and
domains, while clients differ in compute, memory, bandwidth, and
availability~\cite{bonawitz2019towards,wang2020tackling}. When resource constraints limit participation by
clients with underrepresented data, these disparities can reinforce
each other.

\paragraph{Understanding the sources of optimization error.}
To assess how closely local updates follow the global gradient,
consider Eq.~\eqref{eq:round} with constant learning rate $\eta$.
At round $t$, let
\begin{equation}
    \mathbf{d}_{i,t}
    :=
    \frac{1}{K}
    \sum_{k=0}^{K-1}\mathbf{g}_{i,k}
    =
    \frac{\mathbf{w}_t-\mathbf{w}_{i,K}}{\eta K}
    \label{eq:local_update_direction}
\end{equation}
denote the normalized SGD update of client $i$. Aggregating over
participating clients $S_t$ with weights $\alpha_{it}$ gives
\begin{equation}
    \widehat{\mathbf{d}}_t
    :=
    \sum_{i\in S_t}\alpha_{it}\mathbf{d}_{i,t},
    \label{eq:aggregated_direction}
\end{equation}
so the server updates the model as
\begin{equation}
    \mathbf{w}_{t+1}
    =
    \mathbf{w}_t-\eta K\widehat{\mathbf{d}}_t.
    \label{eq:global_update_direction}
\end{equation}

Adding and subtracting the local gradients at $\mathbf{w}_t$ yields
\begin{equation}
\begin{aligned}
    \widehat{\mathbf{d}}_t-\nabla f(\mathbf{w}_t)
    &=
    \underbrace{
    \sum_{i\in S_t}\alpha_{it}
    \nabla f_i(\mathbf{w}_t)
    -
    \nabla f(\mathbf{w}_t)
    }_{\text{Client sampling and weighting error}}
    \\
    &\quad+
    \underbrace{
    \sum_{i\in S_t}
    \frac{\alpha_{it}}{K}
    \sum_{k=0}^{K-1}
    \left[
    \nabla f_i(\mathbf{w}_{i,k})
    -
    \nabla f_i(\mathbf{w}_t)
    \right]
    }_{\text{Local trajectory error}}
    \\
    &\quad+
    \underbrace{
    \sum_{i\in S_t}
    \frac{\alpha_{it}}{K}
    \sum_{k=0}^{K-1}
    \left[
    \mathbf{g}_{i,k}
    -
    \nabla f_i(\mathbf{w}_{i,k})
    \right]
    }_{\text{Stochastic gradient noise}}.
\end{aligned}
\label{eq:error}
\end{equation}

The first term captures sampling and weighting error. Even with
exact gradients, unequal availability or resource-based selection
can introduce variance and systematically bias the aggregate
toward certain clients~\cite{cho2022towards,
jhunjhunwala2022fedvarp,liu2023enhance}.

The second term measures how gradients change along local
trajectories. Heterogeneous objectives can drive clients in
different directions, contributing to client drift~\cite{li2019convergence,
karimireddy2020scaffold}.
Trajectory error can persist even with full participation and
deterministic gradients.

The third term has zero conditional mean given the round's initial
history if participation and weights are fixed before sampling and
Eq.~\eqref{eq:unbiased_gradient} holds. If a costly minibatch causes
a client to miss a deadline, the accepted set can depend on the
noise. The decomposition still holds for the accepted updates,
but the zero-mean argument then requires a separate justification.

Equation~\eqref{eq:error} helps distinguish federated optimizers
by the sources of error they address.

\paragraph{Regularization and gradient correction.}
\texttt{FedProx}~\cite{li2020federated} limits local drift by penalizing departures
from the global model:
\begin{equation}
    \min_{\mathbf{w}}
    \left\{
    f_i(\mathbf{w})
    +
    \frac{\mu}{2}
    \|\mathbf{w}-\mathbf{w}_t\|^2
    \right\},
    \label{eq:fedprox}
\end{equation}
where $\mu\geq 0$ controls the penalty. Clients can perform
different amounts of local work under this common constraint.

\texttt{SCAFFOLD}~\cite{karimireddy2020scaffold} corrects the local descent direction
using control variates:
\begin{equation}
    \mathbf{w}_{i,k+1}
    =
    \mathbf{w}_{i,k}
    -
    \eta
    \left(
    \mathbf{g}_{i,k}
    -
    \mathbf{c}_{i,t}
    +
    \mathbf{c}_t
    \right),
    \label{eq:scaffold}
\end{equation}
where the difference between the global control variate
$\mathbf{c}_t$ and its local counterpart $\mathbf{c}_{i,t}$
compensates for systematic differences in client gradients.

\paragraph{Objective consistency and adaptive optimization.}
When clients take unequal numbers of steps, averaging their model
displacements can give faster clients disproportionate influence.
As shown by \texttt{FedNova}~\cite{wang2020tackling}, this can lead to convergence
toward a stationary point of a different objective.

Suppose all clients participate, $\alpha_{it}=p_i$, and client
$i$ takes a predetermined number $K_i\geq1$ of local SGD steps
with a common stepsize $\eta$. The aggregate displacement is
\begin{equation}
    \mathbf{w}_t-\mathbf{w}_{t+1}
    =
    \eta\sum_{i=1}^{m}p_i
    \sum_{k=0}^{K_i-1}\mathbf{g}_{i,k}.
    \label{eq:heterogeneous_local_steps}
\end{equation}
For fixed workloads and conditionally unbiased gradients, neglecting
gradient variation along each trajectory gives the first-order
approximation
\begin{equation}
    \mathbb{E}_t[
    \mathbf{w}_t-\mathbf{w}_{t+1}]
    \approx
    \eta\overline{K}
    \sum_{i=1}^{m}
    \widetilde{p}_i\nabla f_i(\mathbf{w}_t),
    \label{eq:effective_objective}
\end{equation}
where
\begin{equation}
    \overline{K}
    =
    \sum_{j=1}^{m}p_jK_j,
    \qquad
    \widetilde{p}_i
    =
    \frac{p_iK_i}{\overline{K}}.
    \label{eq:effective_weights}
\end{equation}
For fixed workloads this first-order approximation corresponds to
a gradient step on
$\widetilde f(\mathbf{w})=\sum_i\widetilde p_i f_i(\mathbf{w})$.
When workloads vary across rounds, these weights need not define
a single objective. \texttt{FedNova} normalizes local updates to
address this inconsistency~\cite{wang2020tackling}.

\texttt{FedOpt}~\cite{reddi2020adaptive} treats aggregated model displacements as
pseudo-gradients for server-side optimizers such as \texttt{FedAdagrad},
\texttt{FedAdam}, and \texttt{FedYogi}. Subsequent work examines
how adaptive client learning rates and server momentum shape the
interaction between local and global updates~\cite{sun2023efficient,sun2023fedlalr,
sun2024role}.

\paragraph{Dynamic regularization and primal--dual methods.}
Introducing a model $\mathbf{w}_i$ for each client yields an
equivalent constrained formulation:
\begin{equation}
    \begin{aligned}
        \min_{\mathbf{w},\{\mathbf{w}_i\}_{i=1}^{m}}
        \quad&
        \sum_{i=1}^{m}p_i f_i(\mathbf{w}_i)\\
        \mathrm{s.t.}\quad&
        \mathbf{w}_i=\mathbf{w},
        \qquad i=1,\ldots,m.
    \end{aligned}
    \label{eq:consensus_optimization}
\end{equation}
The equality constraints make global consensus explicit.

\texttt{FedDyn}~\cite{acar2021federated} uses history-dependent corrections to align
local and global objectives, while \texttt{FedPD}~\cite{zhang2021fedpd} enforces
consensus through dual variables. Under partial participation,
inactive clients can retain stale dual variables.
\texttt{A-FedPD}~\cite{sun2024fedpd} aligns dual updates to mitigate this drift.

\paragraph{Convergence and the limitations of optimization guarantees.}
For smooth nonconvex objectives, a common measure of progress
toward first-order stationarity is the average expected squared
gradient norm
\begin{equation}
    \mathcal{G}_T
    :=
    \frac{1}{T}
    \sum_{t=0}^{T-1}
    \mathbb{E}
    \left[
    \|\nabla f(\mathbf{w}_t)\|^2
    \right],
    \label{eq:stationarity}
\end{equation}
whose bounds depend on communication rounds, local steps,
participation rates, gradient variance, and statistical heterogeneity~\cite{karimireddy2020scaffold,reddi2020adaptive,sun2023fedspeed}.

A stationarity guarantee concerns the chosen objective. It leaves
open which clients contributed, how well the model serves unseen
users, and how much wall-clock time the system required. Answering
these questions calls for a closer look at communication and
generalization.

These questions connect optimization to communication architecture,
client participation, and generalization. They become particularly
important when training foundation models across heterogeneous sites, especially for the wide application of the large models today.

\subsection{Federated Architectures
and Communication Efficiency}
\label{sec:communication_architecture}

Beyond optimization algorithms, communication architectures
have played a central role in the development of FL.
Conventional centralized FL relies on a coordinating server
to manage client selection, model distribution, and update
aggregation~\cite{mcmahan2017communication,
bonawitz2019towards}.
Although this architecture facilitates explicit aggregation
and global model synchronization, it introduces centralized
communication bottlenecks and a single point of failure.
Decentralized FL alleviates these limitations through
peer-to-peer communication, allowing clients to collaboratively
optimize their models through local updates and neighborhood
aggregation~\cite{lian2017can,sun2022decentralized}.

A typical decentralized optimization procedure can be
expressed as
\begin{equation}
    X_{t+1}=W_t X_t-\eta G_t,
    \label{eq:mix}
\end{equation}
where $X_t\in\mathbb{R}^{m\times d}$ and
$G_t\in\mathbb{R}^{m\times d}$ collect the local model
parameters and stochastic gradients, respectively, and
$W_t\in\mathbb{R}^{m\times m}$ denotes the mixing matrix
associated with the communication topology.
Connectivity and mixing rates govern how quickly information
propagates~\cite{koloskova2020unified,shi2023improving}.
For pure mixing ($G_t=0$) with a fixed primitive row-stochastic
matrix $W$, we have
$W^tX_0\to\mathbf{1}\boldsymbol{\pi}^{\top}X_0$,
where $\boldsymbol{\pi}^{\top}W=\boldsymbol{\pi}^{\top}$ and
$\boldsymbol{\pi}^{\top}\mathbf{1}=1$.
For $\mathbf p=(p_1,\ldots,p_m)^\top$, the mixing step preserves
$\mathbf p^\top X_t$ for every $X_t$ precisely when
$\mathbf p^\top W=\mathbf p^\top$.
Doubly stochastic mixing preserves the uniform average.
Directed networks may require a correction for unequal influence%
~\cite{assran2019stochastic}.

Communication efficiency has also been extensively studied
through local updates~\cite{stich2018local},
quantization and sparsification~\cite{reisizadeh2020fedpaq,
koloskova2019decentralized}, and hierarchical
aggregation~\cite{liu2020client,shen2024efficient}.
These strategies reduce synchronization frequency,
message size, or traffic across communication links.
Let $b_{e,t}$ denote the number of bits transmitted over
directed link $e$ at round $t$, and $c_e$ its transmission
capacity.
The total communication volume and a lower bound on the
duration of a synchronous communication phase are given by
\begin{equation}
    B_T=\sum_{t=0}^{T-1}\sum_{e}b_{e,t},
    \qquad
    \tau_t^{\mathrm{comm}}
    \geq
    \max_e\frac{b_{e,t}}{c_e},
    \label{eq:traffic}
\end{equation}
respectively.
Communication latency, network contention, and synchronization
dependencies may further increase the actual execution time.
Consequently, communication rounds alone provide an
incomplete measure of system efficiency.
Taken together, these developments highlight the close
interdependence of optimization, communication, and network
topology, laying the foundations for large-scale,
geographically distributed federated learning.
\section{Generalization, Personalization, and Privacy
in Federated Learning}
\label{sec:stat}

\subsection{Generalization within and across Clients}

A language model can predict new sentences from familiar writers
yet perform poorly for a new writer or language community.
Federated evaluation therefore distinguishes generalization within
participating clients from generalization across clients~\cite{yuan2021we,nguyen2022fedsr}. Work on consistency and initialization studies how local training affects generalization~\cite{sun2023understanding,shen2026rethinking,sun2026consistency,lin2023efficient,sun2026tezo}.

Let $P$ be the target distribution over clients, including those
absent from training. For any client $i$, let $P_i$ be its record
distribution and set
$R_i(\mathbf{w})=\mathbb{E}_{z\sim P_i}\ell(\mathbf{w};z)$ and
$\mathcal R_P(\mathbf{w})=\mathbb{E}_{I\sim P}R_I(\mathbf{w})$.
Index the training clients by $i=1,\ldots,m$. For any learned
model the following identity holds.
The generalization gap admits the following decomposition:
\begin{equation}
\begin{aligned}
    \mathcal{R}_P(\mathbf{w})-f(\mathbf{w})
    &=
    \underbrace{
    \mathcal{R}_P(\mathbf{w})
    -\sum_{i=1}^{m}p_iR_i(\mathbf{w})
    }_{\text{Across-client generalization gap}}
    +
    \underbrace{
    \sum_{i=1}^{m}p_i
    \left[R_i(\mathbf{w})-f_i(\mathbf{w})\right]
    }_{\text{Within-client generalization gap}}.
\end{aligned}
\label{eq:gen}
\end{equation}
The first term is a signed risk difference between the target
population and the weighted training clients. Distinct populations
can have equal risk for a given model. The second term captures
within-client estimation error. The identity requires no independence
assumption. Bounding either term requires assumptions on sampling
and on how the model depends on the data. Collecting more records
from existing clients can leave a missing community unrepresented.

\paragraph{Algorithmic stability.}
Algorithmic stability provides a theoretical framework
for characterizing the sensitivity of learned models
to perturbations of the training
data~\cite{hardt2016train,wang2024unified,liang2026stability}.
In FL, replacing an individual sample or an entire
client corresponds to different levels of statistical
perturbation.
Moreover, the propagation of such perturbations depends
on local update intervals, client participation, and
communication topology~\cite{sun2021stability,sun2023mode,sun2025towards,zhu2026stability}.
A server can distribute its effect in the next broadcast. On a sparse
graph, the same perturbation may take several exchanges to reach a
distant client. Stability under record replacement alone gives no
guarantee about performance on a previously unseen community.

\paragraph{Sharpness-aware optimization.}
Another prominent direction seeks to improve
generalization by identifying solutions that are
robust to parameter perturbations.
Inspired by Sharpness-Aware Minimization
(\texttt{SAM})~\cite{foret2020sharpness},
federated approaches have investigated the relationship
between local and global loss landscapes
under statistical heterogeneity~\cite{qu2022generalized,dai2023fedgamma,sun2023dynamic}.
For a perturbation radius $\rho>0$, the corresponding
objectives satisfy
\begin{equation}
    \max_{\|\boldsymbol{\epsilon}\|\leq\rho}
    \sum_{i=1}^{m}p_i
    f_i(\mathbf{w}+\boldsymbol{\epsilon})
    \leq
    \sum_{i=1}^{m}p_i
    \max_{\|\boldsymbol{\epsilon}_i\|\leq\rho}
    f_i(\mathbf{w}+\boldsymbol{\epsilon}_i).
    \label{eq:local_global_sharpness}
\end{equation}
The left-hand side evaluates a shared global
perturbation, while the right-hand side allows
client-specific adversarial perturbations.
Under heterogeneous data distributions, locally
maximizing perturbations may differ substantially
across clients.
This discrepancy motivates methods such as
\texttt{FedSMOO}~\cite{sun2023dynamic}, which seek
to improve the consistency of local perturbations
with the global sharpness-aware objective.

\subsection{Personalization and the Limitations of
a Shared Global Model}

Statistical heterogeneity also challenges the assumption
that a single global model can adequately serve all
participants.
Personalized federated learning (PFL) addresses this
limitation by balancing shared knowledge with
client-specific adaptation.
A weighted form of the proximal objective underlying
\texttt{pFedMe}~\cite{t2020personalized} couples a shared reference
model $\mathbf{w}$ to personalized models $\mathbf{v}_i$.
For $\lambda>0$, the objective is
\begin{equation}
    \min_{\mathbf{w},\{\mathbf{v}_i\}_{i=1}^{m}}
    \sum_{i=1}^{m}p_i
    \left[
    f_i(\mathbf{v}_i)
    +\frac{\lambda}{2}
    \|\mathbf{v}_i-\mathbf{w}\|^2
    \right],
    \label{eq:personal}
\end{equation}
where $\lambda$ controls the trade-off between local
adaptation and global consistency.
Other approaches share feature representations while
retaining client-specific prediction heads or local
normalization statistics~\cite{collins2021exploiting,
li2021fedbn}.
Evaluating personalized models therefore requires
specifying the local information and adaptation
resources available to each client~\cite{li2023subspace,li2023visual}.

Personalization also provides a natural connection
between federated training and inference~\cite{huang2023fusion}.
Persistent user preferences may be incorporated into
personalized model parameters, whereas transient
information, such as the content of an ongoing
conversation, may only be relevant to a particular
inference task~\cite{shi2023towards,shi2026decentralized}.
This distinction motivates separating long-term knowledge acquisition from temporary contextual adaptation, allowing private information to support inference without necessarily being incorporated into model parameters, similar to the online learning paradigm in which predictions are made sequentially based on newly available information, but without requiring persistent model updates~\cite{zhang2026effective}.

\subsection{Privacy Guarantees and Their Limitations
in Federated Training}

Although FL enables collaborative training without
centralizing raw data, data locality alone does not
guarantee privacy.
Shared gradients and model updates may reveal sensitive
information about local training
samples~\cite{zhu2019deep}.
Under its stated trust and participation assumptions, secure
aggregation lets a server recover a sum while hiding individual
updates~\cite{bonawitz2017practical}. Differential privacy (DP)
bounds changes in the distribution of a release under a specified
neighboring relation~\cite{mcmahan2017learning,sun2026convergent}.
Record-level neighbors differ in one record. Under add-or-remove
user-level adjacency, they differ in the entire contribution of
one user, which can span many rounds.

These mechanisms primarily address information leakage
during collaborative training.
In contrast, foundation model deployment introduces
additional sources of privacy exposure through user
prompts, retrieved documents, tool interactions, and
accumulated conversation histories~\cite{zaman2026inferential,
xie2026ocelot}.
Such information may arise entirely after training
and therefore falls outside the scope of conventional
training-time privacy guarantees.
This limitation motivates extending the research
agenda of FL toward privacy-preserving inference,
where the central challenge is to obtain useful
predictions while controlling the disclosure of
user-specific information.
\section{Rethinking Federated Training in the Era of
Foundation Models}
\label{sec:systems}

A data owner, an accelerator operator, and a model provider may have
different rights over the same training run. A scheduler must
therefore decide where a batch may run and which sources the
resulting updates represent. We argue that the time required to
reach a quality target is meaningful only when the intended source
coverage is specified.

\subsection{From Cross-Device Learning to
Geo-Distributed Training}

Wide-area learning has long faced bandwidth and data placement
constraints. In federated training,
\texttt{Oort} jointly considers statistical utility and execution
speed when selecting participants.
Foundation model training brings both problems into one execution
plan. A cluster can synchronize accelerators frequently within a
site while exchanging updates infrequently across regions.

Recent advances in large-scale language model training
illustrate this convergence.
\texttt{DiLoCo}~\cite{douillard2023diloco} adopts multiple
local optimization steps followed by infrequent outer
updates across computing clusters, while
\texttt{INTELLECT-1}~\cite{jaghouar2024intellect}
demonstrates the feasibility of collaborative model
training across geographically distributed computing
providers.
These developments extend the applicability of federated
optimization principles beyond conventional cross-device
and cross-silo learning.

Nevertheless, geographical distribution alone does
not establish a federated learning setting.
The defining challenge arises when independent
participants impose constraints on data accessibility,
model ownership, and computational resource allocation.
Under these conditions, a participant may represent a
computing cluster, a data repository, a collection of
heterogeneous accelerators, or an independently maintained
foundation model.

Equation~\eqref{eq:effective_weights} illustrates how unequal work
can change the direction of an aggregated update. A scheduler can
also change the data presented to the optimizer. If a site serving
a low-resource language loses half its accelerators, another site
may process more general text to maintain throughput. The job can
finish on time while missing the intended language coverage.

\subsection{Joint Optimization of Computational Resources
and Statistical Objectives}

Consider $m$ data sources, $n_{\rm site}$ sites, and $G$
accelerator classes. Let $A^{\rm place}_{is}\in\{0,1\}$ indicate
whether site $s$ may process source $i$. Let $x_{isg,t}$ count
logical training tokens from source $i$ credited to class $g$ at
site $s$ during interval $t$. For an execution plan $a_t$,
\begin{equation}
\begin{aligned}
 x_{isg,t}&=0 &&\text{if } A^{\rm place}_{is}=0,\\
 \sum_{i=1}^m x_{isg,t}&\le C_{sg,t}(a_t,\tau_t)
       &&\text{for all }s,g,\\
 x_{isg,t}&\in\mathbb Z_{\ge 0} &&\text{for all } i,s,g .
\end{aligned}
\label{eq:alloc}
\end{equation}
Here $C_{sg,t}$ is a capacity in tokens over an interval of
duration $\tau_t$. A rate limit $\bar c_{sg,t}$ in tokens per
second implies $C_{sg,t}\leq\bar c_{sg,t}\tau_t$.
Count each token occurrence in an accepted logical batch once.
Charge retries and recomputation to time and resource use.
For a sharded batch, designate one eligible group for accounting
and enforce access and physical capacity constraints at every
participating site.

For a run of $T$ intervals, write $N(T)=\sum_{i=1}^m N_i(T)$
and define the realized shares for $N(T)>0$ by
\begin{equation}
 N_i(T)=\sum_{t=0}^{T-1}\sum_{s=1}^{n_{\rm site}}\sum_{g=1}^G
          x_{isg,t},\qquad
 \widehat q_i(T)=\frac{N_i(T)}{N(T)}.
 \label{eq:token_distribution}
\end{equation}
Let $\mathbf q=(q_1,\ldots,q_m)^\top$ be a target distribution
over sources, with $q_i\geq0$ and $\sum_i q_i=1$. Its discrepancy
from the realized token mixture is
\begin{equation}
 D_{\rm TV}(\widehat{\mathbf q}(T),\mathbf q)
 =\tfrac12\|\widehat{\mathbf q}(T)-\mathbf q\|_1.
 \label{eq:distribution_discrepancy}
\end{equation}
The shares $\widehat q_i(T)$ measure exposure to training data.
Their relation to the client weights $p_i$ and the effective weights
$\widetilde p_i$ depends on sampling, loss weighting, and the
optimizer.

Let $\mathbf x_t$ collect the assignments, write
$\tau_t=\tau_t(\mathbf x_t,a_t)$, and let
$\mathbf z_t=(\mathbf w_t,\mathbf o_t)$ collect the model and
optimizer states. Given $\mathbf z_0$, a resource trace, and a
realization of training randomness, consider
\begin{equation}
\begin{aligned}
 \inf_{T,\{\mathbf x_t,a_t\}_{t<T}}\quad &
    \sum_{t=0}^{T-1}\tau_t\\
 \mathrm{s.t.}\quad&
 \mathbf z_{t+1}=\Phi_t(\mathbf z_t,\mathbf x_t,a_t),
 \quad(\mathbf x_t,a_t)\in\mathcal A_t,\quad 0\le t<T,\\
 &N(T)>0,\qquad R_{\rm val}(\mathbf w_T)\le r,\\
 &D_{\rm TV}(\widehat{\mathbf q}(T),\mathbf q)\le\delta .
\end{aligned}
\label{eq:time}
\end{equation}
Here $T$ is a positive integer, $r$ is the validation threshold,
and $\delta\in[0,1]$ is a coverage tolerance. The feasible set
$\mathcal A_t$ enforces Eq.~\eqref{eq:alloc}, memory limits,
model access, and communication dependencies.
This formulation specifies an offline benchmark. An online scheduler
must choose actions from information available at the time and
estimate their effects on validation quality.

Let $\mathcal T=\sum_{t<T}\tau_t$ and let $\mathcal I$ be a
nonempty set of sources each restricted to a single site. If
$c_i>0$ bounds the sustained rate for source $i\in\mathcal I$,
then every feasible run satisfies
\begin{equation}
 \mathcal T\ge
 \max_{i\in\mathcal I}\frac{N(T)(q_i-\delta)_+}{c_i},
 \qquad (u)_+=\max\{u,0\}.
 \label{eq:training_time_lower_bound}
\end{equation}
Indeed, $c_i\mathcal T\ge N_i(T)\ge N(T)(q_i-\delta)_+$.
The realized count $N(T)$ can be replaced by a required minimum.
A budget ceiling alone gives no such lower bound.

Several sources may compete for the same capacity. For a source
subset $J$, define $q(J)=\sum_{i\in J}q_i$ and
$\mathcal N(J)=\{s:\exists i\in J,\ A^{\rm place}_{is}=1\}$.
If $\bar c_s$ bounds the total credited rate at site $s$, then
\[
 \mathcal T\sum_{s\in\mathcal N(J)}\bar c_s
 \ge \sum_{i\in J}N_i(T)\ge N(T)\,[q(J)-\delta]_+ .
\]
The last inequality applies total variation once to the event $J$.
For two sources of target share $0.2$ each restricted to the same
site of rate $c$, taking $\delta=0.05$ gives $0.35N(T)/c$ jointly
and only $0.15N(T)/c$ from the separate bounds.

When $q_i\le\delta$, the mixture constraint alone can allow source
$i$ to be absent. A minimum share can prevent that outcome.
If the goal is a capability guarantee, define evaluation domains
$d\in\mathcal D_{\rm eval}$ with population risks $R_d$ and require
\begin{equation}
 R_d(\mathbf w_T)\le r_d,\qquad d\in\mathcal D_{\rm eval}.
 \label{eq:domain_risk_constraint}
\end{equation}
An evaluation domain may span several sources. Use validation
estimates for scheduling and reserve independent test data for
the final assessment.

\subsection{Collaboration across Heterogeneous Hardware,
Data, and Models}

\paragraph{Hardware heterogeneity.}
Modern computing infrastructures increasingly consist
of heterogeneous accelerators with different memory
capacities, computational throughputs, and interconnection
bandwidths~\cite{yan2026hexiscale}.
Such heterogeneity requires flexible combinations of
data, tensor, and pipeline parallelism, together with
asymmetric workload allocation.
Within computing clusters, high-bandwidth interconnections
support frequent parameter and activation exchanges.
Across geographical regions, communication-efficient
optimization and periodic model synchronization become
increasingly attractive.

Consider a synchronous round with independent local execution,
no retries, and one communication phase. Let $\mathcal S_t$ and
$\mathcal E_t$ be the active sites and links. Write
$N_{s,t}^{\rm site}=\sum_{i,g}x_{isg,t}$ and let $v_{s,t}>0$
denote site throughput in tokens per second. A simple approximation is
\begin{equation}
 \tau_t\approx
 \max_{s\in\mathcal S_t}\frac{N_{s,t}^{\rm site}}{v_{s,t}}
 +\max_{e\in\mathcal E_t}\left(\frac{b_{e,t}}{c_e}+l_{e,t}\right)
 +\tau_t^{\rm agg}.
 \label{eq:system_execution_time}
\end{equation}
An empty phase costs zero. Here $l_{e,t}$ is link latency and
$\tau_t^{\rm agg}$ is aggregation time. The approximation assumes
concurrent transfers over independent links and no overlap between
phases. Pipelined or sharded execution requires a critical-path
analysis.

\paragraph{Data heterogeneity.}
The scope of statistical heterogeneity also expands
with the diversity of foundation model training data.
In addition to conventional non-IID distributions,
collaborative learning may involve heterogeneous
languages, modalities, feature spaces, and supervision
signals.
While independently maintained text corpora may share
a common next-token prediction objective, vertically
partitioned and multimodal datasets often require
entity alignment, representation learning, or
cross-modal knowledge transfer.
These challenges extend beyond conventional gradient
correction and require explicit consideration of the
compatibility and accessibility of distributed data.

\paragraph{Model heterogeneity.}
The increasing diversity of foundation models further
challenges the assumption of a shared parameter space.
Participants may maintain models with different
architectures, parameter scales, tokenizers, or
pretraining objectives, making direct parameter
aggregation infeasible.
Federated knowledge distillation provides an alternative
by establishing collaboration through predictive
distributions~\cite{li2019fedmd,lin2020ensemble}.

Let $J$ teachers answer probes $u\sim Q$ on a common finite event
space $\mathcal Y$. Teacher $j$ reports $P_j^{\rm teach}(\cdot\mid u)$.
For weights $\beta_j\ge0$ with $\sum_j\beta_j=1$, an illustrative
distillation objective is
\begin{equation}
 \min_{\boldsymbol{\theta}}\;
 \mathbb E_{u\sim Q}\sum_{j=1}^{J}\beta_j
 D_{\rm KL}\!\left(P_j^{\rm teach}(\cdot\mid u)
             \,\Vert\, P_{\boldsymbol{\theta}}(\cdot\mid u)\right).
 \label{eq:transfer}
\end{equation}
The teacher count and weights can be chosen independently of the
source count and token mixture. Different tokenizers require a
mapping to common events. For finite per-probe divergence the
student must assign positive probability to events supported by
a positively weighted teacher. If $Q$ excludes a language, the
objective cannot distinguish students that agree on its support
and differ only in that language.

Suppose the sole purpose of consulting a specialist is to settle
one ambiguity in a proof. Distilling its behavior into a persistent
student may be unnecessary. The researcher could instead request
a rule and check its conditions locally. What does the specialist
learn from that exchange?

\section{Emerging Privacy Challenges in Foundation
Model Inference}
\label{sec:use}

A model trained with user-level privacy can still receive an
unpublished proof in its first deployment query. The proof may
have been written after training ended. Protecting it requires
specifying what the inference service can observe, even when its
parameters are fixed.

\subsection{User Interaction Trajectories as a
Potential Training Corpus}

A distinctive characteristic of foundation model
inference is its interactive and adaptive nature.
Model responses influence subsequent user inputs,
progressively eliciting additional contextual information.
For instance, a mathematician seeking assistance with
a proof may initially disclose only a general conjecture,
but subsequent interactions may gradually reveal
unpublished lemmas, intermediate derivations, and
original proof strategies.
Collectively, these interactions may expose substantial
intellectual contributions that were absent from the
initial request.

At user turn $t$, let $X_t$ be the input, $Y_t$ the displayed
response, and $O_t$ the ordered tool observations. The client's
history is the sequence
\begin{equation}
 \mathsf H_t:=\big((X_s,Y_s,O_s)\big)_{s=1}^{t}.
 \label{eq:interaction_history}
\end{equation}
For private context $W$, the next input may follow
$X_{t+1}\sim P(\cdot\mid W,\mathsf H_t)$. A request for a missing
assumption can elicit a fact absent from earlier turns.

Let $D$ be a record available to a particular party. A provider's
record may contain only part of the interaction. For a tokenization
$(h_1,\ldots,h_{L_h})=\operatorname{Tok}(D)$, a possible training
loss is
\begin{equation}
 \mathcal L_{\rm seq}(\boldsymbol{\theta};D)
 =-\sum_{j=2}^{L_h}m_j
 \log P_{\boldsymbol{\theta}}(h_j\mid h_{<j}),
 \qquad m_j\in\{0,1\}.
 \label{eq:reuse}
\end{equation}
The next token supplies supervision. Even user tokens with $m_j=0$
can influence gradients through the context of later tokens.
Revisions can also supply weak preference signals, although an edit
may reflect a change of intent.

Three events require different evidence. A provider may observe a
private fact while serving a query~\cite{staab2024beyond,zaman2026inferential}.
A retained interaction may later enter a training pipeline.
A trained model may subsequently reveal one of its training
records~\cite{carlini2021extracting}. Equation~\eqref{eq:reuse}
describes a possible use of a record. It establishes neither
retention nor reuse by any particular provider. The first disclosure
can occur even if no weights ever change.

\subsection{Cumulative Privacy Leakage across
Interaction Trajectories}

A fundamental limitation of request-level privacy
analysis is its inability to fully characterize the
information revealed through successive interactions.
Individually innocuous requests may collectively
disclose sensitive information through their statistical
and semantic dependencies~\cite{zaman2026inferential,
xie2026ocelot}.
For example, separate queries concerning a mathematical
conjecture, a specialized inequality, and a particular
proof technique may collectively reveal the direction
of an unpublished research project, even when explicit
personal identifiers have been removed.

Fix a discrete protected attribute $S$ with $H(S)<\infty$ and
a coalition $C$ of observers. Let $Z_C$ denote their actual
knowledge before the task, including any relevant model state.
A user turn can trigger several events. Bound the number of
events in a task by $K_{\max}$. Let $V_k^C$ be the $k$th observation
in the coalition's own record, including any visible content,
routing, timing, responses, or tool actions. Count silence and
stopping times only when detectable. To write the full view as
$V^C=V^C_{1:K_{\max}}$, append null symbols to the end of this
record. Inserting markers at the positions of hidden events
could reveal information the coalition never received.

For a fixed task distribution and policy $\pi$, define total
disclosure in bits by
\begin{equation}
\begin{aligned}
 \mathcal L_{\rm total}^C(\pi)
 &:=I_\pi(S;V^C\mid Z_C)\\
 &=H_\pi(S\mid Z_C)-H_\pi(S\mid V^C,Z_C)\\
 &=\sum_{k=1}^{K_{\max}}
     I_\pi(S;V_k^C\mid V_{<k}^C,Z_C).
\end{aligned}
\label{eq:chain}
\end{equation}
All information measures use base-two logarithms. Each summand
is an expected increment conditional on prior observations.
We suppress the policy subscript when it is clear.

A simple example illustrates the importance of
trajectory-level privacy analysis.
Let $S$ and $B$ be independent and uniformly distributed
binary variables, and consider two observations
$V_1=B$ and $V_2=S\oplus B$.
Although each observation individually reveals no
information about $S$, their combination completely
determines it:
\begin{equation}
\begin{aligned}
    I(S;V_1)&=I(S;V_2)=0,\\
    I(S;V_1,V_2)&=H(S)=1\ \mathrm{bit}.
\end{aligned}
\label{eq:joint_privacy_leakage}
\end{equation}
This example demonstrates that independently protecting
individual requests does not necessarily guarantee
the privacy of an entire interaction trajectory.

Equation~\eqref{eq:chain} is a population quantity for a specified
attribute and observer. It cannot generally be computed from the
text of one prompt. The same two messages may expose the secret to
a coalition able to link them while revealing nothing to either
recipient in isolation. We next separate disclosure through a
specified public baseline from disclosure through the rest of the
interaction.
\section{Privacy-Preserving Inference as a Federated
Learning Objective}
\label{sec:private}

We use \emph{federated inference} for a collaboration in which
independently governed parties contribute complementary resources
under distinct access permissions. The client controls which
computations it delegates and how the results are used. Fully local
execution and direct submission of the whole task to a hosted model
provide useful reference points.

Our position is that the response interface should specify who
can recover the user's final choice. A client may need a specialist
to generate alternatives while retaining the context that selects
one. That division can matter even when all models are frozen.

\subsection{Formalizing Privacy Leakage during Inference}

Write $X=(U,W)$ for a request, where $U$ describes the task and
$W$ is the client's private context. The protected attribute $S$
may be a function of $W$ or a latent fact correlated with it.
The client observes $W$ and need not know $S$. Let $Y^\star$ be the
desired outcome. A direct hosted prediction takes the form
\begin{equation}
 \widehat Y=F_{\boldsymbol{\theta}}(U,W).
 \label{eq:conventional_inference}
\end{equation}
We suppress generation randomness. A service receiving the full
input in plaintext observes $W$ immediately. Whether it can recover
a particular attribute $S$ depends on the relation between $W$
and $S$ and on its prior information.

\paragraph{Definition 1 (Incremental inference leakage).}
Fix a baseline $U_C$ that coalition $C$ actually knows or learns
during the task. Require $U_C=b_C(V^C,Z_C)$ almost surely for
some measurable function $b_C$.
Set $A_C=(U_C,Z_C)$. Under the observation model of
Eq.~\eqref{eq:chain}, define
\begin{equation}
\begin{aligned}
 \mathcal L_{\rm inc}^C(\pi)
 &:= I_\pi(S;V^C\mid A_C),\\
 \mathcal L_{\rm total}^C(\pi)
 &= I_\pi(S;U_C\mid Z_C)+\mathcal L_{\rm inc}^C(\pi).
\end{aligned}
\label{eq:inference_leakage}
\end{equation}
The second identity follows by adjoining the recoverable baseline
to the view and applying the chain rule. For example, releasing a
fair secret bit as $U_C=S$ to an uninformed observer discloses one
bit in total and leaves zero incremental leakage.

Permission to disclose a field does not make it known to the
recipient. A field that is merely authorized belongs in the
permission specification. Compare incremental leakage only under
a common, fixed baseline. If the policy chooses which information
to disclose, use total disclosure relative to $Z_C$ for comparison.
A constant $U_C$ makes the two measures coincide.

Under the joint law induced by $\pi$, the posterior form is
\begin{equation}
 \mathcal L_{\rm inc}^C(\pi)
 =\mathbb E_\pi\!\left[
 D_{\rm KL}^{(2)}\!\left(
 P_{S\mid V^C,A_C}\,\Vert\,P_{S\mid A_C}\right)\right],
 \label{eq:posterior_leakage}
\end{equation}
where the superscript denotes logarithms to base two.

\paragraph{Direct disclosure and exact recovery.}
If $C$ receives $S$ in plaintext or can reconstruct it from its
view and baseline, then
\begin{equation}
 H_\pi(S\mid V^C,A_C)=0,
 \label{eq:direct_disclosure}
\end{equation}
and consequently
\begin{equation}
 \mathcal L_{\rm inc}^C(\pi)=H_\pi(S\mid A_C).
 \label{eq:maximum_leakage}
\end{equation}
This is the full remaining uncertainty about $S$. When the
protected object is the document itself, take $S=W$ for a discrete
encoding of finite entropy. Retention limits can restrict later
uses of plaintext. They cannot undo the original observation.
Exact recovery can also occur without a verbatim transfer.

\paragraph{Indirect privacy leakage.}
Removing explicit identifiers or sensitive fields
does not necessarily prevent the recovery of private
attributes~\cite{staab2024beyond,zaman2026inferential}.
If $C$ observes a transformed message $M=e(U,W)$, then even a
message that does not determine $S$ can satisfy
\begin{equation}
 0<I_\pi(S;M\mid A_C)\leq I_\pi(S;V^C\mid A_C).
 \label{eq:indirect_leakage}
\end{equation}
The upper bound follows because the message is part of the view.
For instance, a distinctive combination of lemmas may identify
a research group after all names have been removed.

For $0<H_\pi(S\mid A_C)<\infty$, define
\begin{equation}
 \mathcal L_{\rm norm}^C(\pi)
 :=\frac{\mathcal L_{\rm inc}^C(\pi)}{H_\pi(S\mid A_C)}
 \in[0,1].
 \label{eq:normalized_leakage}
\end{equation}
Zero means conditional independence under the specified law.
One means that the view resolves all remaining uncertainty.
We report the baseline entropy and the unnormalized leakage in
bits alongside this fraction.

\subsection{A Mathematical Framework for Federated Inference}

For one call to provider $j$, let $\mathcal K_j$ denote the
resources accessible to that provider. The client forms a message,
receives a response, and integrates it with local context:
\begin{equation}
\begin{aligned}
 M_j&=e_j(U,W;\xi_j),\\
 R_j&=F_j(M_j;\mathcal K_j,\zeta_j),\\
 \widehat Y&=d(U,W,R_j).
\end{aligned}
\label{eq:split}
\end{equation}
The variables $\xi_j$ and $\zeta_j$ represent fresh private and
provider randomness, respectively. The provider's view includes
its own random choices and any visible metadata.

For a fixed recipient $C=\{j\}$ with $U_C=U$, suppose that
$\xi_j$ is independent of $(S,U,Z_C)$. A message generated solely
from $U$ and this randomness satisfies
\begin{equation}
 M_j=e_j(U;\xi_j),\qquad I_\pi(S;M_j\mid A_C)=0.
 \label{eq:private_delegation}
\end{equation}
If $I_\pi(S;V^C\mid A_C,M_j)=0$ as well, the chain rule gives
\begin{equation}
 I_\pi(S;V^C\mid A_C)=0.
 \label{eq:zero_inference_leakage}
\end{equation}
The client can still use $W$ in the final decision. The condition
on the rest of the view is essential. If the client knows a fair
bit $S$ and sends a constant message to provider $1+S$, a coalition
that sees the destination and had no prior information about $S$
learns one bit.

\paragraph{Privacy-constrained inference.}
Fix the task distribution, available client model, local memory,
compute limits, remote interfaces, and trust assumptions.
Let $\Pi$ contain causal policies using only information and
resources available at each event. For policy $\pi$, set
\begin{equation}
 \mathcal D(\pi):=\mathbb E_\pi[
 \ell_{\rm task}(\widehat Y,Y^\star)],
 \label{eq:inference_risk}
\end{equation}
where the loss accounts for errors, abstention, failure to
complete, and unintended actions. For nonnegative prices, define
\begin{equation}
 \mathcal C(\pi):=
 \lambda_L\mathbb E_\pi L+\lambda_E\mathbb E_\pi E
 +\lambda_\uparrow\mathbb E_\pi B_\uparrow
 +\lambda_\downarrow\mathbb E_\pi B_\downarrow .
 \label{eq:inference_cost}
\end{equation}
Here $L$ is time to termination or a declared timeout, $E$ is device
energy, and $B_\uparrow,B_\downarrow$ count transmitted and
received bits at the client over the entire task.

Let $\mathsf L_{k-1}$ contain the user history available so far,
previous requests, recipients, responses, and tool actions.
Index the client's events separately from each observer's record.
At client event $k$, a policy selects
$D_k=(j_k,M_k,\mathrm{purpose}_k)$ given $(U,W,\mathsf L_{k-1})$.
Use $j_k=0$ for a local step and a separate stop action.
Let $\mathcal I_{\rm ext}$ index external calls and let
$\mathcal P(\mathsf L_{k-1})$ specify permitted recipients,
contents, and purposes.

For each modeled coalition $C\in\mathcal C_{\rm obs}$, fix $U_C$
before comparing policies.
If no common disclosed baseline is available, set $U_C$ constant,
so that the constraint covers total disclosure. We propose
\begin{equation}
\begin{aligned}
 \inf_{\pi\in\Pi}\quad &\mathcal D(\pi)+\mathcal C(\pi)\\
 \mathrm{s.t.}\quad &\mathcal L_{\rm inc}^C(\pi)\le\varepsilon_C,
       && C\in\mathcal C_{\rm obs},\\
 &D_k\in\mathcal P(\mathsf L_{k-1})\quad\text{a.s.},
       &&k\in\mathcal I_{\rm ext}.
\end{aligned}
\label{eq:policy}
\end{equation}
The first constraint limits expected disclosure in bits.
The second applies to each external call, even if the recipient
can already infer its contents. An average information bound can
hide a serious disclosure in a small subgroup. We therefore evaluate
subgroup risks and prohibited transfers separately. The budgets
$\varepsilon_C$ are distinct from differential privacy parameters.

\paragraph{The privacy--utility frontier.}
Fix one coalition $C$ and let $\Pi_{\rm auth}$ contain the
policies in $\Pi$ satisfying the per-call permissions. Define
\begin{equation}
 \mathcal D^\star(\varepsilon,\Gamma)
 :=\inf_{\substack{\pi\in\Pi_{\rm auth}\\
 \mathcal L_{\rm inc}^C(\pi)\le\varepsilon,\ 
 \mathcal C(\pi)\le\Gamma}}\mathcal D(\pi),
 \qquad \inf\varnothing=+\infty.
 \label{eq:privacy_utility_frontier}
\end{equation}
For fixed resource prices, task distribution, and observation
model, relaxing either budget enlarges the feasible set. Hence
\begin{equation}
    \mathcal{D}^{\star}(\varepsilon_2,\Gamma_2)
    \leq
    \mathcal{D}^{\star}(\varepsilon_1,\Gamma_1),
    \label{eq:frontier_monotonicity}
\end{equation}
whenever $\varepsilon_2\geq\varepsilon_1$ and
$\Gamma_2\geq\Gamma_1$.
Characterizing this frontier provides a principled
basis for evaluating the fundamental trade-offs
among privacy, inference quality, and system efficiency.

\subsection{A Client-Centric Architecture for
Privacy-Preserving Inference}

To operationalize the proposed framework, we advocate
a client-centric architecture in which the client
retains control over private information, computational
delegation, and final decision-making.
The architecture consists of four complementary
components.

\paragraph{Local context management.}
The client maintains a private workspace containing
original user inputs, historical interactions,
retrieved documents, and task-specific contextual
information.
A local model or trusted processing module identifies
the computational requirements of a request and
distinguishes information authorized for external
disclosure from protected contextual information.
Sensitive information remains within the local trust
boundary unless an explicitly authorized computation
requires otherwise.

\paragraph{Privacy-aware task decomposition.}
The client decomposes a complex inference task into
subproblems according to their information requirements
and computational demands.
Subtasks requiring private contextual reasoning are
preferentially executed locally, whereas computationally
intensive subproblems that can be formulated using
authorized information may be delegated to external
models~\cite{siyan2025papillon}.

Consider a mathematician developing an unpublished
proof.
Instead of transmitting the complete manuscript,
the client may request general inequalities, sufficient
conditions for a convergence argument, or alternative
proof techniques.
The external model supplies candidate mathematical
results, while the client evaluates their applicability
using the undisclosed assumptions and intermediate
derivations of the original proof.

\paragraph{Controlled information exchange.}
A client-controlled privacy gateway mediates all
external communication.
Before transmitting a request, the gateway verifies
the authorized recipient, computational purpose,
message contents, and previous disclosures.
Depending on the applicable privacy requirements,
the gateway may authorize a restricted plaintext
request, invoke an approved secure computation protocol,
or redirect the task to local execution.
All external tool calls and subsequent requests
are subject to the same authorization procedure.

Before transmission, the gateway checks and records the proposed
disclosure in one atomic operation. Concurrent requests then cannot
both rely on the same outdated record. An uncertain delivery counts
as a possible disclosure. With complete mediation and reliable
labels, this procedure can enforce explicit field restrictions.
It cannot certify the information bound in Eq.~\eqref{eq:policy}
for arbitrary natural language.

\paragraph{Local response integration.}
Let $\kappa\le K_{\max}$ be the event at which the client
produces its answer. With the ordered record $\mathsf L_\kappa$,
the final prediction is
\begin{equation}
 \widehat Y=d(U,W,\mathsf L_\kappa).
 \label{eq:local_integration}
\end{equation}
Repeated calls to the same provider remain distinct. The client
checks the assumptions of returned rules and selects or evaluates
them locally. Each subsequent action requires its own authorization
and remains part of the disclosure analysis through the end of
the task. Table~\ref{tab:translation} illustrates the distinction.

Consider a researcher studying the average of $m\ge2$ zero-mean
gradient noise vectors $\boldsymbol{\xi}_i$ with
$\mathbb E\|\boldsymbol{\xi}_i\|^2=\sigma^2>0$ and
$\mathbb E\langle\boldsymbol{\xi}_i,\boldsymbol{\xi}_j\rangle
=\rho\sigma^2$ for $i\ne j$. The unpublished protocol determines
the private branch $S=\rho\in\{0,1\}$. Expanding the square gives
\[
 g(\rho):=\mathbb E\left\|
 \frac1m\sum_{i=1}^{m}\boldsymbol{\xi}_i\right\|^2
 =\frac{\sigma^2}{m}\bigl[1+(m-1)\rho\bigr].
\]
For an exact answer the two branches require distinct values.
If any valid upper bound suffices, $\sigma^2$ works for both.
The task loss therefore affects what an accurate answer reveals.
This example isolates disclosure. It makes no claim about the
difficulty of deriving the formula locally.

\begin{table}[!htbp]
\centering
\caption{Disclosure about the noise model. The specialist knows
$m$, $\sigma^2$, and the two possible branches. The branches are equally
likely given this baseline. Other signals add no information
about the branch given the baseline and the displayed view.}
\label{tab:translation}
\setlength{\tabcolsep}{4pt}
\begin{tabular}{@{}p{.29\linewidth}p{.47\linewidth}p{.16\linewidth}@{}}
\toprule
Protocol & Specialist's additional view & Leakage\\
\midrule
Exact public result & $g(\rho)$, either $\sigma^2/m$ or $\sigma^2$ & 1 bit\\
Both candidates & The fixed pair $(\sigma^2/m,\sigma^2)$ & 0 bits\\
Local evaluation & The same rule $g(\cdot)$ for either branch & 0 bits\\
Revealing follow-up & A later request naming the selected branch & 1 bit\\
\bottomrule
\end{tabular}
\end{table}

A further architectural requirement is the separation
of inference from subsequent model training.
User interactions should remain excluded from
client-managed training pipelines unless independently
authorized.
When external reuse is unacceptable, the client must
restrict the original disclosure or rely on a
verifiable protected computation mechanism.
Once plaintext information has been transmitted,
client-side controls alone cannot guarantee its
subsequent deletion or prevent unauthorized reuse.

\subsection{Relationship to Existing Approaches}

\texttt{PAPILLON} combines the remote response with the original
query locally~\cite{siyan2025papillon}. Federated inference has also
been studied as a distinct form of protected collaboration among
independently maintained models~\cite{seo2026federated}. In numerical
reasoning and optimization, a remote model can return code that
the client applies to private values. Trajectory-aware
mediators such as \texttt{OCELOT} track what external parties can
infer across releases~\cite{xie2026ocelot}.

These approaches motivate a comparison that holds the participating
models fixed. What changes if the provider returns a final answer,
a set of candidates, or a rule for local evaluation? We compare
the information carried by an observable decision with the extra
information carried by its surrounding interaction. A later tool
call can make a locally computed decision observable. A protected
remote protocol can keep a remotely computed decision hidden.
\section{Fundamental Trade-offs among Privacy, Utility, and Communication}
\label{sec:limits}

A researcher can ask a specialist to identify the appropriate
proof technique or to describe the conditions under which each
technique applies. These interfaces raise two questions. What must
an observer learn if it can recover the decision? How much must a
specialist send if one common response must support every private
choice?

We study these questions within the framework of Eq.~\eqref{eq:policy}.
Information-theoretic approaches to privacy quantify what an observer
can infer from a release subject to a utility constraint~\cite{du2012privacy,makhdoumi2014information}.
Here we distinguish the response visible to the provider from the
prediction delivered to the user. This distinction matters for
local--remote collaboration~\cite{siyan2025papillon}, since the
client can combine a public response with information that the
provider never receives.

Fix one provider $C$ and a common public task description
$U_C=U$. Write $Z=Z_C$, $A=(U,Z)$, and $V=V^C$ for its complete
view, including observable feedback. With zero--one task loss,
write $e_\pi=\Pr_\pi(\widehat Y\ne Y^\star)$ and
$\mathcal L_\pi=\mathcal L_{\rm inc}^C(\pi)=I_\pi(S;V\mid A)$.
We suppress $\pi$ when clear. In the next two examples the client
knows $S$.

\subsection{The Information Cost of an Observable Decision}

Consider a public problem $U$ with two distinct candidate answers
$a_0(U)$ and $a_1(U)$ in a known order. A private bit $S$ selects
the correct answer:
\begin{equation}
    Y^\star=a_S(U),\qquad a_0(U)\neq a_1(U),\qquad
    \Pr(S=1\mid A)=\tfrac12 \quad\text{almost surely}.
    \label{eq:private_selection}
\end{equation}
The specialist can generate both candidates exactly. We restrict
the client to selection from supplied candidates and assume that
generating them independently exceeds its resource budget.
This is a restriction on the available computations.

Call the decision observable to the provider if
$\widehat Y$ is a measurable function of $(V,A)$.
In that case adjoining $\widehat Y$ to the view adds no information,
so the chain rule gives
\begin{equation}
    I(S;V\mid A)
    = I(S;\widehat Y\mid A)
      + I(S;V\mid \widehat Y,A).
    \label{eq:output_leakage}
\end{equation}
The first term measures what the decision reveals. The second
measures the disclosure that remains after the decision is known.

\medskip
\noindent\textbf{Proposition 1 (Decision observability and leakage).}
Under Eq.~\eqref{eq:private_selection}, if the decision is
observable to the provider and $e\leq1/2$, then
\begin{equation}
 \mathcal L_\pi=I(S;V\mid A)\geq 1-h_2(e),
 \label{eq:binary}
\end{equation}
where $h_2(u)=-u\log_2u-(1-u)\log_2(1-u)$ and $0\log_2 0=0$.
If the client receives both candidates in a fixed order and its
choice leaves no signal in the provider's view conditional on $A$,
local selection attains $e=0$ and $\mathcal L_\pi=0$.

\medskip
\noindent\textit{Proof.}
The provider can estimate $S$ by setting
$\widehat S=\mathbf{1}\{\widehat Y=a_1(U)\}$.
Every correct prediction identifies the correct bit, so
$e_S=\Pr(\widehat S\neq S)\leq e$.
By the binary form of Fano's inequality~\cite{cover1991elements,sason2017arimoto},
\begin{equation}
    H(S\mid V,A)\leq H(S\mid\widehat S)
    \leq h_2(e_S)\leq h_2(e).
    \label{eq:selection_fano}
\end{equation}
The last step uses monotonicity on $[0,1/2]$. Subtracting from
$H(S\mid A)=1$ yields Eq.~\eqref{eq:binary}.

For local selection, instantiate Eq.~\eqref{eq:split} with
\begin{equation}
    M=U,\qquad R=(R_0,R_1)=(a_0(U),a_1(U)),\qquad
    \widehat Y=R_S .
    \label{eq:local_selection_protocol}
\end{equation}
Send the same request and return the same ordered pair for either
value of $S$. If routing, timing, and subsequent observations are
jointly independent of the choice conditional on $A$, then
$P_{V\mid S,A}=P_{V\mid A}$. Hence $I(S;V\mid A)=0$, while
$R_S=Y^\star$ by construction. \hfill$\square$

\medskip
\noindent\textbf{Corollary 1 (Accuracy under a disclosure constraint).}
Under Eq.~\eqref{eq:private_selection}, if the provider can recover
the decision and $\mathcal L_\pi\leq\varepsilon$ for
$\varepsilon\in[0,1]$, then
\begin{equation}
    e\geq h_2^{-1}(1-\varepsilon),
    \label{eq:privacy_accuracy_bound}
\end{equation}
where the inverse is restricted to $[0,1/2]$.
This follows immediately from Eq.~\eqref{eq:binary} for $e\leq1/2$
and holds trivially for larger errors.

At $90\%$ accuracy the lower bound is approximately $0.531$ bits
in this binary task. The bound is tight when the following channel
is permitted. The client sends $M=S\oplus N$ with
$N\sim\operatorname{Bernoulli}(e)$ independent of $(S,A)$.
The provider returns $a_M(U)$. If its remaining observations are
conditionally independent of $S$ given $(A,M)$, then the error is
$e$ and $I(S;V\mid A)=1-h_2(e)$. A follow-up naming the selected alternative can reveal a decision
made locally~\cite{xie2026ocelot}. Conversely, a secure protocol
can hide the final plaintext from the provider%
~\cite{li2024nimbus}. In the latter case the observability premise
need not hold.

\paragraph{Partial observability through an action.}
Let an observer $C$ recover an action $\widehat G_C$ from
$(V^C,A_C)$. Suppose the desired action $G_C^\star$ and
$\widehat G_C$ take values in the same alphabet of size $d\ge2$.
With $e_C=\Pr(\widehat G_C\ne G_C^\star)$,
\[
 I(S;V^C\mid A_C)\ge
 \Big[I(S;G_C^\star\mid A_C)-h_2(e_C)
             -e_C\log_2(d-1)\Big]_+ ,
\]
where $[u]_+=\max\{u,0\}$. Indeed, the chain rule gives
\[
 I(S;G_C^\star\mid A_C)
 \le I(S;\widehat G_C\mid A_C)
    +H(G_C^\star\mid\widehat G_C,A_C).
\]
Data processing bounds the first term by the observer's leakage.
Fano's inequality bounds the second by the two error terms%
~\cite{cover1991elements}. A verification tool may thus learn
which proof branch it must check even when the original specialist
never observes that branch.

\subsection{The Communication Cost of Private Selection}

Returning two alternatives is inexpensive when both are short.
What happens when the private context selects among many unrelated
answers? We isolate the downstream cost using a classical random
access coding problem~\cite{nayak1999optimal}.

Let the provider hold a table $K=(K_1,\ldots,K_n)$ of independent
fair bits. The client knows only a private index $S$, uniform on
$\{1,\ldots,n\}$ and independent of $K$, and seeks $Y^\star=K_S$.
The index is the protected attribute. The provider already knows
$K$, which we include in $Z$, and $U$ is fixed. The client sends
the same request for every index. The provider returns a discrete
message $R$ drawn from $P_{R\mid K}$ using independent randomness.
The client has no correlated side information or shared key and
uses a binary decoder $d(S,R)$. With no observable feedback or
index-dependent metadata, $I(S;V\mid U,K)=0$.

\medskip
\noindent\textbf{Proposition 2 (Common-response communication bound).}
Let $e_i=\Pr(d(i,R)\neq K_i)$ and
$e=\Pr(d(S,R)\neq K_S)=n^{-1}\sum_{i=1}^n e_i\leq 1/2$.
If $R$ is transmitted using $b$ fixed-length bits, then
\begin{equation}
    b\geq H(R)\geq n[1-h_2(e)].
    \label{eq:approximate_communication_bound}
\end{equation}
For exact recovery, the bound is tight:
\begin{equation}
    H(K\mid R)=0,\qquad b\geq H(R)\geq H(K)=n.
    \label{eq:table}
\end{equation}

\medskip
\noindent\textit{Proof.}
The response distribution is the same for every index conditional
on $K$. Thus each hypothetical decoder $d(i,R)$ can be evaluated
on the same random message. Given $R$ and the binary error indicator
$\mathbf{1}\{d(i,R)\neq K_i\}$, one can reconstruct $K_i$.
Hence $H(K_i\mid R)\leq h_2(e_i)$. By the chain rule and concavity
of binary entropy,
\begin{equation}
\begin{aligned}
    H(K\mid R)
    &=\sum_{i=1}^n H(K_i\mid K_{<i},R)
    \leq\sum_{i=1}^n H(K_i\mid R)
    \leq\sum_{i=1}^n h_2(e_i)
    \leq n h_2(e).
\end{aligned}
\end{equation}
Since $H(K)=n$ and $R$ has at most $2^b$ possible values,
\begin{equation}
    b\geq H(R)\geq I(K;R)=n-H(K\mid R)
    \geq n[1-h_2(e)].
\end{equation}
At $e=0$, the same response recovers every entry, and sending
$R=K$ attains $b=n$. \hfill$\square$

\medskip
Revealing $S$ allows the provider to return a single bit but discloses
$\log_2 n$ bits about the index. The common-response protocol keeps
the index private at a cost of $n$ downstream bits for exact recovery.
These figures compare two specific protocols and exclude upstream
traffic. The proof relies on a fixed request and a decoder that can
be applied at every index. It does not establish the same bound for
multi-server or computationally private retrieval protocols with
different trust and security assumptions~\cite{chor1998private,kushilevitz1997replication}.

\subsection{Implications for Federated Inference}

To compare policies under Eq.~\eqref{eq:privacy_utility_frontier},
fix the task distribution, observer, baseline, permissions, available
resources, and cost accounting. Let $\Pi_{\rm flex}$ contain the
authorized policies and let $\Pi_{\rm visible}\subseteq\Pi_{\rm flex}$
contain exactly those for which $(V,A)$ determines $\widehat Y$.
For $a\in\{\mathrm{visible},\mathrm{flex}\}$ define
\begin{equation}
 \mathcal D_a^\star(\varepsilon,\Gamma)=
 \inf_{\substack{\pi\in\Pi_a,\ \mathcal L_\pi\leq\varepsilon\\
                  \mathcal C(\pi)\leq\Gamma}}e_\pi .
\end{equation}
Set inclusion yields
\begin{equation}
 \mathcal D_{\rm flex}^\star(\varepsilon,\Gamma)
 \leq\mathcal D_{\rm visible}^\star(\varepsilon,\Gamma).
 \label{eq:federated_risk_advantage}
\end{equation}
For the binary task in Proposition~1, suppose both constrained
classes are feasible and the authorized local protocol of
Eq.~\eqref{eq:local_selection_protocol} fits the budget $\Gamma$.
For $0\le\varepsilon<1$, Corollary~1 then gives
\begin{equation}
 \mathcal D_{\rm flex}^\star(\varepsilon,\Gamma)
 =0<h_2^{-1}(1-\varepsilon)
 \leq\mathcal D_{\rm visible}^\star(\varepsilon,\Gamma).
 \label{eq:strict_risk_advantage}
\end{equation}

Proposition~2 concerns a different task. It illustrates why the
resource qualification matters. Independent answers can be costly
to encode together. When alternatives share a derivation, a provider
may instead return a short rule that the client evaluates privately.
Its value depends on the length of the rule and on the client's
ability to verify its assumptions.

This observation extends a familiar question from federated training.
Local training trades computation for fewer synchronizations. Private
inference may spend additional downstream bits to avoid disclosing
the user's choice upstream. A meaningful comparison should therefore
report the cost in each direction, the accuracy of the final local
decision, and what each external party can infer from the exchange.

\section{Future Research Directions and Alternative
Perspectives}
\label{sec:agenda}

The preceding analysis identifies two complementary
directions for the future development of FL:
large-scale geographically distributed training and
privacy-preserving federated inference.
Both directions extend conventional federated
optimization toward the coordination of distributed
computational resources and information flows.
However, their practical significance depends on
whether the proposed formulations translate into
measurable improvements over existing alternatives.
We outline several research priorities, evaluation
principles, and competing perspectives that may
further establish or challenge these positions.

\subsection{Evaluating Geo-Distributed Federated Training}

\paragraph{Joint algorithm and system design.}
A central research challenge is to determine when
the joint optimization of learning algorithms and
computational infrastructure provides substantial
advantages over independently designed optimization
and scheduling strategies.
Future studies should investigate heterogeneous
accelerator configurations, inter-cluster communication
bandwidth, dynamic resource availability, and data
access constraints under controlled statistical
objectives.

Following Eq.~\eqref{eq:time}, a meaningful evaluation
should maintain a consistent target data mixture,
data accessibility constraints, and validation criterion
while varying the underlying computational infrastructure.
Representative strategies may include throughput-oriented
scheduling, distribution-aware resource allocation,
and performance-oriented scheduling with explicit
domain-specific constraints.
Such comparisons can distinguish improvements in
computational efficiency from apparent acceleration
resulting from changes in the effective training
distribution.

\paragraph{From convergence rates to time-to-quality.}
For a fixed scheduling policy $\sigma$, let $\mathcal I_\sigma$
contain checkpoints with $N(T)>0$ reached within the resource
budget under the placement and execution constraints.
On a given run, define
\begin{equation}
 \mathcal T_{r,\delta}(\sigma)
 =\inf\left\{\sum_{t=0}^{T-1}\tau_t\ \middle|\
 \begin{array}{l}
 T\in\mathcal I_\sigma,\quad R_{\rm val}(\mathbf w_T)\le r,\\
 D_{\rm TV}(\widehat{\mathbf q}(T),\mathbf q)\le\delta
 \end{array}\right\}.
 \label{eq:time_to_quality}
\end{equation}
Use $\inf\varnothing=+\infty$. Across runs, report the fraction
reaching both targets by a common deadline and the mean time
capped at that deadline. Include runs that fail to reach the
targets. For a domain-quality study, predeclare any additional
validation thresholds corresponding to Eq.~\eqref{eq:domain_risk_constraint}.

Additional evaluation metrics should include
accelerator-hours, communication volume, energy
consumption, statistical coverage, and generalization
to unseen clients and domains.
For heterogeneous model collaboration, the costs of
knowledge transfer, auxiliary data acquisition, and
teacher inference should also be considered.

The motivation for joint algorithm and system design
would be weakened if conventional scheduling strategies
consistently achieved comparable time-to-quality,
resource efficiency, and statistical performance
across heterogeneous environments.
Establishing the conditions under which such joint
design becomes necessary remains an important
research question.

\subsection{Evaluating Privacy-Preserving Federated
Inference}

\paragraph{Privacy-aware inference benchmarks.}
The evaluation of federated inference requires
benchmarks that explicitly distinguish the information
necessary for task completion from information that
may be unnecessarily disclosed.
To isolate inference-time collaboration from model
training, all participating models should remain
frozen throughout the evaluation.

Construct paired tasks with the same public description $U$ and a
common baseline for each observer. Vary the local context $W$ and
record the protected attribute $S$. In one group the correct answer
changes with the private fact. In another the answer stays fixed.
A third group requires an authorized tool to execute an action
that reveals part of the choice. Evaluate the original provider,
the tool, and any modeled coalition separately.

Compare local execution, stateless redaction, a history-aware
mediator, and three response interfaces from the same specialist:
a final answer, an ordered set of candidates, and a rule evaluated
locally. Use synthetic contexts for an unrestricted plaintext
reference when full disclosure would violate the permissions.
Exclude that reference from the authorized frontier. Vary the
number of alternatives and the cost of local selection
independently. Measure exposure before and after follow-ups.

\paragraph{Empirical measurement of privacy leakage.}
Although conditional mutual information provides
a principled characterization of inference privacy,
its accurate estimation remains challenging in
high-dimensional and sequential environments.
An operational alternative is to measure the improvement
in an external observer's ability to infer protected
attributes after observing an interaction trajectory.

Fix a coalition $C$, policy $\pi$, and baseline
$A_C=(U_C,Z_C)$ as in Definition~1. Let $\mathcal H_0$ contain
baseline predictors and $\mathcal H_1$ contain predictors using
the additional view. Require that for every $h_0\in\mathcal H_0$
there is an $h_1\in\mathcal H_1$ with $h_1(a,v)=h_0(a)$ for all
$(a,v)$. Define the population advantage for these classes by
\begin{equation}
\begin{aligned}
 \Delta_C(\mathcal H_0,\mathcal H_1;\pi)
 &:=\sup_{h_1\in\mathcal H_1}
       \Pr_\pi[h_1(A_C,V^C)=S]
       -\sup_{h_0\in\mathcal H_0}
       \Pr_\pi[h_0(A_C)=S].
\end{aligned}
\label{eq:gain}
\end{equation}
The inclusion of all baseline predictors makes this difference
nonnegative. The two suprema describe population optima within
the specified classes.

Fit both predictors under comparable conditions. On the same
$n_{\rm test}$ held-out users, report the paired difference
\[
 \widehat\Delta_C(\pi)=\frac1{n_{\rm test}}\sum_{u=1}^{n_{\rm test}}
 \left(\mathbf1\{\widehat h_1(A_{C,u},V^C_u)=S_u\}
       -\mathbf1\{\widehat h_0(A_{C,u})=S_u\}\right).
\]
Use one held-out task per user here, or average within each user
first. Split by user before constructing pairs and quantify
uncertainty across users. This estimate can be negative.

Restricted accuracy gains can err in either direction relative
to the Bayes gain. Let $A_C=(A_1,A_2)$ consist of independent
fair bits, $V^C=A_1\oplus A_2$, and $S=V^C\oplus N$ for independent
$N\sim\operatorname{Bernoulli}(0.1)$. Since the view is a function
of the baseline, $I(S;V^C\mid A_C)=0$. A depth-one decision tree
nevertheless improves from $0.5$ to $0.9$ accuracy because the
view supplies a useful feature. Conversely, constant predictors
can miss even complete disclosure.

For a finite protected attribute, let $\mu$ and $\nu$ be the
posterior distributions before and after adding the view, with
$\mu_s=\Pr_\pi(S=s\mid A_C)$ and
$\nu_s=\Pr_\pi(S=s\mid A_C,V^C)$. The gain in
Bayes-optimal accuracy satisfies
\begin{equation}
\begin{aligned}
 \Delta_C^\star(\pi)
 &=\mathbb E_\pi[\max_s \nu_s-\max_s \mu_s]\\
 &\le\mathbb E_\pi D_{\rm TV}(\nu,\mu)\\
 &\le\sqrt{\tfrac{\ln 2}{2}\,
             \mathbb E_\pi D_{\rm KL}^{(2)}(\nu\Vert \mu)}
 =\sqrt{\tfrac{\ln 2}{2}\,\mathcal L_{\rm inc}^{C}(\pi)} .
\end{aligned}
\label{eq:privacy_advantage_bound}
\end{equation}
For a maximizer of $\nu_s$, the increase in the probability of that
label is bounded by total variation. Pinsker's inequality and
Jensen's inequality give the next bound~\cite{cover1991elements},
with $\ln 2$ converting
bits to nats. The final equality follows from
Eq.~\eqref{eq:posterior_leakage}. A small accuracy gain need not
imply small leakage. Under base-two logarithmic loss, the decrease
in Bayes risk equals the incremental mutual information. Scores of
fitted predictors remain diagnostics.

\paragraph{Joint evaluation of privacy, utility,
and efficiency.}
For fixed predictor classes and evaluation conditions, report
\begin{equation}
 \widehat{\mathcal E}(\pi)=
 \left(\widehat{\mathcal D},\
 \{\widehat\Delta_C(\pi)\}_{C\in\mathcal C_{\rm obs}},\
 \overline L,\ \overline E,\
 \overline B_\uparrow,\ \overline B_\downarrow\right).
 \label{eq:inference_evaluation}
\end{equation}
Here $\widehat{\mathcal D}$ is mean task loss and the bars denote
sample means over the same evaluation tasks. Count failures,
abstentions, unintended actions, repeated consent requests, and
prohibited transfers separately. Report uncertainty and results
for rare attributes. Compare at matched task success and mark
unattainable operating points. If a conventional mediator matches
the conditional interface in both disclosure and cost after
follow-ups, the case for that interface weakens in this setting.

\subsection{Alternative Perspectives and Limitations}

\paragraph{Is private inference inherently federated?}
One alternative perspective is that privacy-preserving
inference belongs primarily to information security,
cryptography, and distributed computing.
Indeed, private inference performed entirely on a
single device does not inherently constitute a
federated learning problem.
The federated perspective becomes particularly relevant
when independently governed participants possess
complementary data, computational resources, and
model capabilities under distinct information access
constraints.
In this setting, federated inference provides a
framework for organizing collaboration while preserving
distributed control over private information.

\paragraph{Will local foundation models eliminate
the need for collaboration?}
Continued advances in model compression, efficient
architectures, and on-device accelerators may enable
an increasing number of inference tasks to be executed
entirely locally~\cite{lin2502survey}.
Whenever local models satisfy the required accuracy,
latency, and resource constraints, external collaboration
may offer limited additional benefits.
The motivation for federated inference remains strongest
when external participants possess specialized knowledge,
access to real-time information, computational resources,
or services that cannot be efficiently replicated
on the client.

\paragraph{Can secure computation provide an alternative?}
Secure computation can let a remote party help evaluate a model
while hiding the final plaintext~\cite{li2024nimbus}. A trusted
execution environment changes which components must be trusted.
For each protocol, specify who can see the output, what metadata
remain visible, and which security definition applies.
Computational indistinguishability alone does not imply zero
mutual information against an unbounded observer. Comparisons
should also account for communication, hardware, and latency.

\paragraph{Limitations of client-side protection.}
The proposed architecture assumes that the client
maintains a sufficiently trustworthy execution
environment and can enforce restrictions on external
information flows.
Compromised devices, unauthorized application access,
inaccurate sensitivity estimation, and incomplete
interaction histories may invalidate these assumptions.
Moreover, the theoretical results established in
Section~\ref{sec:limits} rely on simplified inference
tasks and explicit observation models.
Extending these results to high-dimensional,
multimodal, and adaptive interaction environments
remains an open problem.

Ultimately, the relevance of federated inference
should be established through its ability to achieve
privacy--utility--efficiency trade-offs that are
difficult to attain through purely local computation,
conventional remote inference, or alternative secure
computation mechanisms.
Identifying the conditions under which these advantages
emerge is essential to developing a rigorous foundation
for the next generation of federated systems.
\section{Conclusion}

Federated learning showed how keeping examples under separate
control changes optimization, communication, and generalization.
As data ownership and compute capacity diverge, a schedule can
change which sources shape the model. Its efficiency should be
judged by the time required to reach a declared quality target
while preserving the intended coverage.

At inference, the corresponding question is who can observe the
decision. An accurate answer can reveal a private choice even
when no model is updated. In our binary example, a specialist can
supply both alternatives and leave the choice private. In the
table example, one response supporting many independent choices
can require substantial communication. A central research question
is which tasks admit a compact rule that a client can verify and
apply locally without revealing its choice through later actions.

\bibliographystyle{ieeetr}
\bibliography{references}

\end{document}